\documentclass[conference]{IEEEtran}
\IEEEoverridecommandlockouts

\usepackage{placeins}
\usepackage{cite}
\usepackage{multirow}
\usepackage{booktabs}
\usepackage{arydshln}
\usepackage{amsmath,amssymb,amsfonts}
\usepackage{algorithmic}
\usepackage{graphicx}
\usepackage{textcomp}
\usepackage{dblfloatfix}
\usepackage{hyperref}
\usepackage{xcolor}
\usepackage{makecell}
\DeclareUnicodeCharacter{2212}{-}
\def\BibTeX{{\rm B\kern-.05em{\sc i\kern-.025em b}\kern-.08em
\usepackage{orcidlink}
    T\kern-.1667em\lower.7ex\hbox{E}\kern-.125emX}}
\begin{document}
\bstctlcite{IEEEexample:BSTcontrol}

\title{Is Multi-View Always Better? PRISM-ECG: Evaluating Representations for ECG Classification
}


\author{\IEEEauthorblockN{Eduardo de Moura Campos, Giovani D Lucafo, Diego Furtado Silva, Alneu de Andrade Lopes}
\IEEEauthorblockA{\textit{Institute of Mathematical and Computer Sciences (ICMC)}, \textit{University of São Paulo}, São Carlos, Brazil \\
\{[educampos,giovanilucafo,diegofsilva,alneu]@usp.br \}}}\maketitle
\begin{abstract}
Multi-view representations have been used to improve ECG classification. However, the transformations defining each view are often chosen ad hoc, while controls for model capacity and ensemble effects are frequently overlooked, leaving unclear which representations benefit different tasks and whether gains arise from view diversity itself. We present PRISM-ECG, a systematic evaluation of 12 ECG transformations into series, image and graph views under a common protocol, with task-specific view selection and a final evaluation registered before accessing the test sets. Across three datasets, gradient boosting on selected views achieves AUROC close to MiniROCKET using mathematically defined features. On PTB-XL, a graph neural network achieves AUROC within 0.3 points of a 33.6M-parameter CNN with 58$\times$ fewer parameters. In a post-hoc analysis, its fusion with Inception1D outperforms that CNN and achieves a similar point estimate to the next-best fusion, Inception1D + ResNet1D101, with approximately 34$\times$ fewer parameters. On Chapman--Shaoxing, explicit rhythm features remain strongest, illustrating the task dependence of representation utility.
\end{abstract}


\section{Introduction}
\label{Introd}

Cardiovascular diseases are among the leading causes of death worldwide \cite{tsao2023heart}. The electrocardiogram (ECG) is a widely available, non-invasive diagnostic tool that records the temporal dynamics of the heart's electrical activity. As rich sources of information, time series can be transformed into alternative representations that make different relationships explicit: spectral views reveal frequency patterns, image representations capture temporal structure, and graphs encode relationships between observations.

In that sense, multi-view learning has emerged as one technique to take advantage of different representations of the data, enhancing the quality of the learning process, improving accuracy. Liu et al. \cite{liu2025multimodal} propose a two-branch model that fuses a transformer over the raw signal with a residual network over wavelet packet coefficients, attributing the performance gain to the complementarity of the two representations. However, the two representations are chosen a priori and not compared against alternatives, and the branch ablation controls neither for the generic gain of combining two branches of the same representation \cite{gontijo-lopes2022no} nor for the change in model capacity when a branch is removed. The fusion also comes at a computational cost, as the model requires roughly 18M parameters.

\begin{figure}
    \centering
    \includegraphics[width=0.99\linewidth]{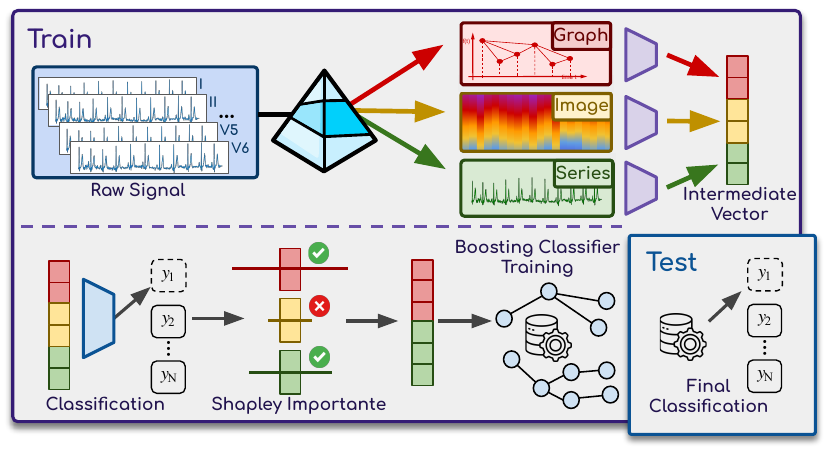}
    \caption{PRISM-ECG Pipeline}
    \label{PRISMpipeline}
\end{figure}

Related approaches share similar limitations. For ECG classification, Kutluana et al. \cite{kutluana2024classification} investigate a single visibility graph transformation. In the EEG domain, Belhadi et al. \cite{belhadi2025enhanced} explore a composed transformation (series-to-spectrum-to-graph) and assess the contribution of its components through ablation. Similarly, Maurer et al. \cite{maurer2026xgnn4mi} propose a configurable GNN framework for ECG classification, modeling spatial relationships between leads and temporal dependencies through predefined graph structures. Although these studies explore different representations and, in some cases, evaluate their components, none systematically compares alternative representation families to guide view selection.

The closest work to ours is Oladunni and Wong \cite{oladunni2025rethinking}, who show that adding frequency-domain features to a time/time-frequency ECG fusion can reduce performance. However, their study considers three predefined domains without controlling for same-model ensemble effects. PRISM-ECG extends this analysis to a broader set of series, image, and graph representations, with task-specific view selection and explicit ensemble controls.

We propose PRISM-ECG, illustrated in Fig.~\ref{PRISMpipeline}. Instead of operating only on the original time-series domain, PRISM-ECG evaluates 12 transformations that reorganize the raw signal into series, image and graph structures. Although these transformations create no new information, we show that a task-specific reorganization of the signal both improves the performance of handcrafted features and enables a graph neural network to reach performance comparable to the strongest CNN on PTB-XL  while requiring over $50\times$ fewer parameters.

PRISM-ECG was evaluated on three datasets: PTB-XL, Chapman-Shaoxing and CODE-15\% \cite{ribeiro2020automatic}. On all three datasets, a gradient boosting model on the selected views achieves similar point estimates against MiniROCKET, the strongest generic time-series extractor, with no significant difference, while achieving higher AUROC than catch22 and tsfresh using features with explicit mathematical meaning, supporting feature-level transparency in the sense of Lipton \cite{lipton2018mythos}. On two of the three datasets, a graph neural network on the best single view showed no statistically significant difference from the strongest CNN baseline. An equal-weight fusion of this network with Inception1D improved on Inception1D beyond the gain of an ensemble of two Inception1D models that differ only in random initialization, but this improvement was significant only on PTB-XL.

\noindent\textbf{Main contributions:}
\begin{itemize}
    \item A systematic evaluation of 12 series, image and graph transformations of the ECG under a common protocol, showing that the most useful views depend on the task. For instance, views selected for diagnostic
    classification do not transfer to rhythm classification.
    \item On three datasets, a gradient boosting model on task-selected transparent features that achieves similar point estimates against MiniROCKET, the strongest generic time-series extractor, with no significant difference.
    \item A graph neural network achieving AUROC within 0.3 percentage points of the strongest CNN baseline on PTB-XL with over 50$\times$ fewer parameters. Its post-hoc fusion with Inception1D significantly outperforms the CNN and same-model ensembling on PTB-XL, while achieving point estimates close to the next-best heterogeneous fusion, Inception1D + ResNet1D101, on PTB-XL and CODE-15\%, with approximately 34$\times$ fewer parameters.
\end{itemize}

\section{Methodology}
\label{Method}
To evaluate how multi-view representation learning could advance ECG analyses, we employed the pipeline shown in Figure \ref{PRISMpipeline}. For each dataset, a train-test split is conducted to ensure no data leakage. The training instances are then reorganized into graph or image and summarized by tabular descriptors such as catch22 for the original time-series, or graph statistics for graph transformations. 

A summary of the transformations employed in this work and the features used can be seen in Table \ref{views} (re-parameterization of the same object or readout share a player (HVG/LPHVG, GASF/GADF), so that credit is not split between near-duplicates).

The intermediate vector is used to estimate the contribution of each view to the task with Shapley values \cite{rozemberczki2022shapley}. Each player is a view, with re-parameterizations of the same readout grouped into a single player (e.g., HVG and LPHVG, GASF and GADF) so that credit is not split among variants; a player made of Gaussian noise features is added as a placebo. 

The value of a coalition is the macro AUROC on the validation fold of a linear discriminant analysis (LDA) classifier with Ledoit--Wolf shrinkage, trained on the training folds using only the features of the players in the coalition, each reduced to 20 principal components (fitted on the training folds) so that players of different sizes contribute the same dimensionality; the empty coalition has value 0.5. LDA was chosen because it is fast and stable enough to be refitted for every coalition: with 13 players, all $2^{13}$ coalitions are evaluated and the Shapley values are computed exactly. 

The placebo receives a Shapley value of $-0.001$, while every real view receives between $0.016$ and $0.054$. Because LDA measures only linearly accessible information, the Shapley values are used as a first screening rather than as a selection rule: the final set of views is chosen by comparing candidate coalitions with the gradient-boosting classifier on the validation fold. Only the features of the retained views proceed to feature pruning and to the final classifier. All fitting is done on the training folds, and the held-out test fold is not used at any point during selection.
After the filtering step, a final boosting model is trained and evaluated on the test set to ensure a faithful evaluation. No tuning was performed using the test-set results; the pre-registered analyses i shown at the anonymous  repository \footnote{\href{https://anonymous.4open.science/r/InterpretECG-038B/}{ anonymous repository containing experiment setup and hyperparameters.}}.

A second evaluation asks whether the best views for gradient boosting also make good inputs for deep models. We therefore train a graph neural network on the selected view and compare it with deep models trained on the raw signal, using one representative per architecture family. Finally, we evaluate whether view diversity provides gains beyond random-initialization ensembles and explore the accuracy–complexity trade-off through complexity-constrained gradient boosting.

\noindent\textbf{Baselines.} We compare against four baselines computed on the original ECG series: catch22, a compact set of 22 time-series descriptors; tsfresh \cite{christ2018time}, a large-scale time-series feature extractor used to assess whether a richer feature set alone explains performance gains; NeuroKit2 \cite{makowski2021neurokit2}, providing rhythm features derived from R-peak detection (e.g., RR intervals, heart rate variability, and approximate PR/QT intervals); and MiniROCKET \cite{dempster2021minirocket}, a strong time-series baseline using random convolutional kernels and ridge regression.

catch22, tsfresh, and NeuroKit2 share PRISM-ECG's feature pruning and classifier. NeuroKit2 and MiniROCKET were added after registration; MiniROCKET's regularization grid was extended because the original grid selected its upper bound. We did not reimplement other multi-view ECG methods, such as WResHDual-ViT \cite{liu2025multimodal}, because their code is not publicly available and their results depend on implementation details not fully specified in the original papers; we contacted the authors to request the code, but it was not available by the time of submission.

We compare our GNN with deep models trained on the raw signal, using one representative per architecture family: a convolutional network (xresnet1d101), a multi-scale convolutional network (Inception1D), a recurrent network (bidirectional LSTM), and an attention-based network (transformer). We also include ECG-IMN and xgnn4mi as interpretable models. We adapt ECG-IMN to the multi-label superclass task using its published architecture and training configuration. Our xresnet1d101 implementation reproduces the result reported in the PTB-XL benchmark (macro AUROC 0.928 on fold 10). Deepecg-kit \cite{hicks2026deepecg} was used in the model's implementation. 

\noindent\textbf{Datasets.} We evaluate three ECG datasets. PTB-XL \cite{wagner2020ptbxl} contains 21,799 twelve-lead, 10-second recordings from 18,869 patients. We use the 100\,Hz release and five diagnostic superclasses (NORM, MI, STTC, CD, HYP), retaining 21,388 records with at least one label.

Chapman--Shaoxing \cite{zheng2020chapman} contains 10,646 records (one per patient). We retain eight rhythm classes after excluding AVNRT, AVRT, and SAAWR (31 records), yielding 10,615 records. This finer classification avoids the AUROC saturation ($>0.98$) observed with four rhythm groups. For CODE-15\% \cite{ribeiro2020automatic}, we use all 18 released parts, retaining 10-second recordings and one exam per patient (92,619 records; six diagnostic labels). The original signals are sampled at 400\,Hz and stored with symmetric zero padding to 4,096 samples. We remove the padding before resampling the 4,000-sample recordings to 100\,Hz. Labels originate from the CODE annotation process and may contain diagnostic noise.

\noindent\textbf{Preprocessing.} PTB-XL is used at 100\,Hz, while external datasets are resampled to 100\,Hz using polyphase filtering, yielding $12\times1000$ signals in millivolts. No additional filtering, baseline correction, per-record normalization, or beat delineation is performed; no records are excluded for noise or electrode failure, and degenerate features are retained.

\noindent\textbf{Splits.} All datasets use ten patient-disjoint folds: the official \texttt{strat\_fold} assignment for PTB-XL and fixed-seed partitions for Chapman–Shaoxing and CODE-15\%. We use two evaluation regimes. Exploratory analyses train on folds 1–7, validate on fold 8, and evaluate on fold 9, leaving fold 10 untouched. Confirmatory analyses follow the standard PTB-XL protocol (train 1–8, validate 9, test 10), enabling comparison with published benchmarks. All test-fold accesses are logged and reported separately.

\noindent\textbf{Statistical analysis.} We report mean macro AUROC over five seeds, with 95\% confidence intervals from 2,000 bootstrap resamples of test records. Each resample uses identical indices across models, and AUROC is averaged over seeds. Paired differences are computed within each resample, with significance assessed by whether their 95\% interval excludes zero. Intervals reflect test-sample uncertainty conditional on the trained models; without seed variability. Confidence intervals spanning zero are treated as inconclusive rather than evidence of equivalent performance.

\noindent\textbf{GNN architecture.} \emph{Input graphs.} Each of the 12 leads (1000 samples, 100\,Hz) is converted into its own graph; the 12 graphs of a record are processed by the same network (shared weights). On PTB-XL and CODE-15\% the graph is the line graph $L(\mathrm{HVG})$ of the horizontal visibility graph. On Chapman the graph is the Takens recurrence network Amplitudes. Values are standardized with a single scalar mean and standard deviation computed on the training set, so the scale in mV is preserved.

\noindent\textbf{Node and edge features.} In $L(\mathrm{HVG})$, each node $(i,j)$ has six features: $x_i$, $x_j$, $\min(x_i,x_j)$ (chord level), $|x_i-x_j|$ (step), $\log(j-i)$ (span), and $(i+j)/2000$ (position). Edges have four relation types (forward/backward fan and chain) and carry the shared sample value $x_s$. In recurrence networks, nodes have two features ($x_t$, $t/1000$), while edges encode temporal direction (past/future) and log span $\log|j-i|$.

\noindent\textbf{Architecture.} A 64-dimensional MLP embeds node features, followed by a learned lead embedding and four residual, relation-aware message-passing layers with edge features. Each lead graph is summarized by mean and max pooling; the 12 summaries are concatenated and passed through a two-layer classification head (256 hidden units). Leads share GNN weights and interact only in the head. All the remaining parameters can be seen at the  anonymous repository.

\noindent\textbf{Training.} All datasets use the same configuration: binary cross-entropy, AdamW ($10^{-3}$ learning rate, $10^{-2}$ weight decay), a one-cycle schedule, 50 epochs, and batch size 32. The checkpoint maximizing validation macro AUROC is evaluated on the test set, with no dataset-specific tuning.

\noindent\textbf{Extraction time.} On PTB-XL, computing the 12 feature families takes 5.1\,s per record with NetworkX and 0.96\,s with an equivalent Numba/SciPy-sparse implementation. For comparison, tsfresh, NeuroKit2, catch22, and MiniROCKET take 1.30, 0.19, 0.016, and 0.008\,s, respectively. Single-thread latencies were averaged over 20 records on an i9-10K, excluding JIT compilation. The end-to-end time is dominated by view extraction.
\noindent\textbf{Test fold usage.} On PTB-XL, the test fold was read for 18 model configurations (91 logged reads, including seeds, repeated seed-42 checks and re-analyses of stored scores). Six are ours: three pre-registered before the first read (the boosting on the frozen 537-feature list and the directed and undirected $L(\mathrm{HVG})$ GNNs) and three post-hoc analyses declared as such (a 15-leaf boosting, a CNN on the scalogram and a shrinkage LDA). No hyperparameter, epoch, feature list or threshold of any reported model was selected on the test fold. None of these accesses informed the selection of models, views or hyperparameters. The logs for Chapman--Shaoxing and CODE-15\% are available in the repository.

\section{Results}
\label{Results}

\begin{figure}
    \centering
    \includegraphics[width=1.0\linewidth]{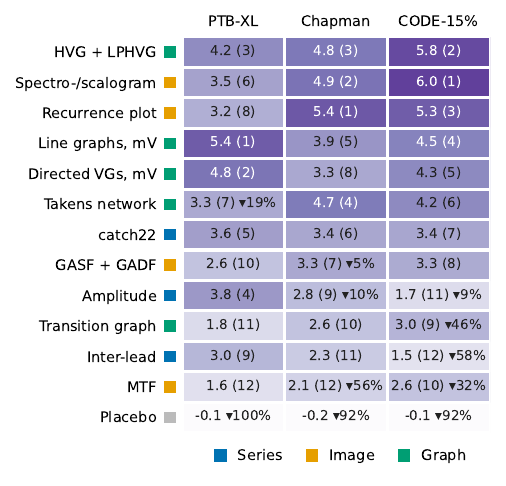}
   \caption{Shapley analysis across datasets. Values indicate Shapley contributions (AUROC percentage points), with ranks in parentheses. Downward arrows indicate the percentage of coalitions in which adding the view reduces the Ledoit--Wolf LDA's validation AUROC.}
    \label{Shapley}
\end{figure}

\noindent\textbf{Ablation.} The line graph was selected because its mV features ranked first on validation and in the PTB-XL Shapley analysis (Fig.~\ref{Shapley}). Table~\ref{tab:ablation} shows that directed message passing provides most of the gain (+1.23 points on HVG; +0.36 on $L(\mathrm{HVG})$). Without direction, the line graph adds +0.97 points; with direction, the difference becomes negligible to +0.10. This suggests that $L(\mathrm{HVG})$ mainly benefits fixed readouts by exposing second-order HVG relationships as first-order features.

\begin{table}[!htbp]\centering
\caption{GNN ablation on PTB-XL (exploratory test fold 9, mean $\pm$ sd over 3 seeds). Same architecture and training; only the input graph and the use of edge direction change. Both $L(\mathrm{HVG})$ variants were also pre-registered and evaluated on the test fold: the directed model reaches 92.49 against 92.03 for the undirected one, consistent with the exploratory gain.}
\label{tab:ablation}
\begin{tabular}{lcc}\toprule
Graph & Undirected & Directed\\\midrule
HVG & 91.47 $\pm$ 0.06 & 92.70 $\pm$ 0.16\\
$L(\mathrm{HVG})$ & 92.44 $\pm$ 0.18 & \textbf{92.81} $\pm$ 0.02\\\bottomrule
\end{tabular}\end{table}

\begin{figure}[t]
    \centering
    \includegraphics[width=0.8\linewidth]{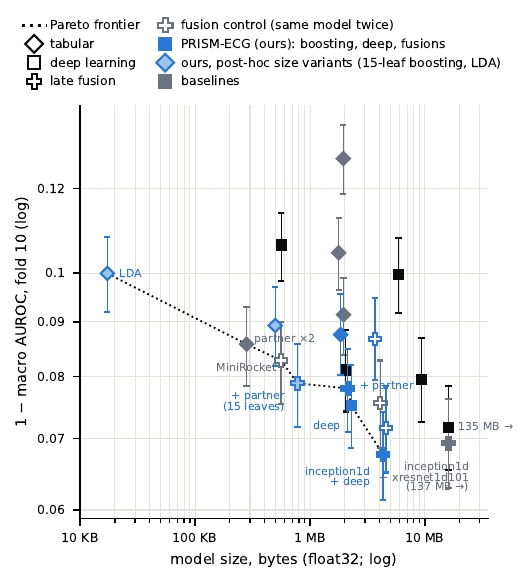}
    \caption{Bytes count vs. error (1 - macro AUROC, log scales) on the sealed PTB-XL test set (fold 10). Points are means over 5 seeds; bars are 95\% bootstrap intervals over records. Shape encodes the model class and colour the authorship. catch22 and xresnet1d101 lie outside the plotted range; their true values are given in their labels.}
    \label{ParetoPTB-XL}
\end{figure}

Fig.~\ref{ParetoPTB-XL} shows the accuracy--complexity frontier on the PTB-XL dataset. Catch22, NeuroKit2 and ECG-IMN \cite{thambawita2026ecg} lie in the low-parameter, low-accuracy region, below the frontier. On the right side, the transformer, the bidirectional LSTM and xresnet1d101 are dominated: other models reach lower error with fewer parameters.

The frontier begins with MiniROCKET, with about 70k parameters and a macro AUROC of 91.4\%. Among single tabular models, PRISM-ECG (boosting) ranks second, above tsfresh, although the difference is not significant (paired 95\% CI [$-0.01$, $+0.78$]). 
The frontier then continues with two late fusions: an equal-weight ensemble of two MiniROCKET models trained with different seeds, and the fusion of PRISM-ECG (boosting) with MiniROCKET.

In the deep-model region, from about half a million parameters onward, only PRISM-ECG (deep) and its fusion with Inception1D lie on the frontier; all other deep models and fusion controls are dominated. Both fusions involving PRISM-ECG are post-hoc analyses, and the frontier is drawn from point estimates; we discuss differences between neighboring points only where the paired confidence interval excludes zero. 

On PTB-XL, the fusion of Inception1D and PRISM-ECG (deep) outperforms xresnet1d101 (93.24\% vs.\ 92.83\% macro AUROC; paired difference +0.41 points, 95\% CI [0.14, 0.69]). It also exceeds the next-best fusion, Inception1D + xresnet1d101 (34M parameters), by 0.16 points, although the difference is inconclusive (95\% CI [−0.05, 0.40]). A post-hoc 15-leaf boosting variant, selected on validation data, reduces model size by 73\% (1.84 to 0.50,MB) at an observed cost of 0.17 AUROC points on PTB-XL (95\% CI [−0.30, 0.10]); on Chapman--Shaoxing and CODE-15\%, it occupies the first point of the accuracy--complexity frontier.

\noindent\textbf{Generalization analyses} To assess generalization, we evaluated Chapman–Shaoxing and CODE-15\%. Validation-set Shapley rankings (Fig \ref{Shapley}) vary across datasets: the best views for CODE-15\% (spectrogram/scalogram), Chapman–Shaoxing (recurrence plot), and PTB-XL ($L(\mathrm{HVG})$) rank 6th, 8th, and 4th–5th, respectively, on the other datasets. The placebo ranks below all real views.

Table~\ref{resultsnondeep} summarizes the macro AUROC of the handcrafted models. The advantage of PRISM-ECG (boosting) over tsfresh is larger on these datasets than on PTB-XL, and significant on CODE-15\% (+0.89 points, paired 95\% CI [0.46, 1.32]) but not on Chapman--Shaoxing (1.02, [$-0.29$, 2.56]). Against MiniROCKET, no difference is significant on any dataset ($-0.18$, $+0.70$ and $-0.46$ points on PTB-XL, Chapman--Shaoxing and CODE-15\%, respectively, with all intervals including zero). NeuroKit2 achieves the highest AUROC on Chapman–Shaoxing (97.9\%), but is significantly outperformed on PTB-XL and CODE-15\%.

\label{genall}

Finally, we evaluated post-hoc equal-weight fusion of PRISM-ECG with validation-selected partners: NeuroKit2 on Chapman–Shaoxing and MiniROCKET otherwise. Fusion significantly outperformed a two-seed PRISM-ECG ensemble on all datasets (+0.70 to +1.19 AUROC points), but surpassed the partner's two-seed ensemble only on PTB-XL (+0.48, 95\% CI [0.25, 0.71]). Thus, complementarity is asymmetric: partner models consistently improve PRISM-ECG, whereas PRISM-ECG provides a significant additional gain only on PTB-XL.

\begin{table}[t]
\centering
\footnotesize
\setlength{\tabcolsep}{0.5pt}
\renewcommand{\arraystretch}{1.1}
\caption{Tabular models: macro AUROC (\%) on the test sets, with paired bootstrap 95\% CIs. Best result per block in bold. In the fusion block, partner is the best non-PRISM tabular model on the validation set of each dataset. $^\dagger$Post-hoc analysis.}
\label{resultsnondeep}
\resizebox{\columnwidth}{!}{%
\begin{tabular}{lccc}
\toprule
Model & PTB-XL & Chapman & CODE-15\% \\
\midrule
\multicolumn{4}{l}{\textit{Handcrafted features}} \\
\cmidrule(r){1-1}
catch22    & 87.2[86.2,88.1] & 93.1[91.0,94.7] & 96.1[95.6,96.5] \\
tsfresh    & 90.9[90.1,91.6] & 95.8[94.1,97.4] & 96.8[96.4,97.3] \\
NeuroKit2  & 89.5[88.7,90.4] & \textbf{97.9}[97.1,98.6] & 97.3[96.9,97.7] \\
MiniROCKET & \textbf{91.4}[90.7,92.2] & 96.2[94.3,97.5] & \textbf{98.2}[97.7,98.6] \\
PRISM-ECG  & 91.2[90.5,92.0] & 96.9[95.7,97.9] & 97.7[97.4,98.1] \\
\midrule
\multicolumn{4}{l}{\textit{Fusion (two models)$^\dagger$}} \\
\cmidrule(r){1-1}
\makecell[l]{partner +\\ \quad partner}     & 91.7[91.0,92.5] & 97.9[97.1,98.7] & 98.3[97.8,98.7] \\
\makecell[l]{PRISM-ECG +\\ \quad PRISM-ECG} & 91.3[90.5,92.1] & 96.9[95.7,98.0] & 97.8[97.4,98.1] \\
\makecell[l]{PRISM-ECG +\\ \quad partner}   & \textbf{92.2}[91.5,92.9] & \textbf{98.1}[97.4,98.8] & \textbf{98.5}[98.2,98.8] \\
\bottomrule
\end{tabular}
}
\end{table}

\begin{table}[t]
\centering
\small
\setlength{\tabcolsep}{0.5pt}
\renewcommand{\arraystretch}{1.1}
\caption{Deep models: macro AUROC (\%) on the test sets, with paired bootstrap 95\% CIs. Best result per block in bold. PRISM-ECG denotes the graph neural network on the graph reading of the best single view on the validation set of each dataset: the line graph of the HVG on PTB-XL and CODE-15\%, and, on Chapman--Shaoxing, the Takens recurrence network, which reads as a graph the recurrence matrix of the best view, the recurrence plot. $^\dagger$Post-hoc analysis.}
\label{resultsdeep}
\resizebox{\columnwidth}{!}{%
\begin{tabular}{lccc}
\toprule
Model & PTB-XL & Chapman & CODE-15\% \\
\midrule
\multicolumn{4}{l}{\textit{Deep models}} \\
\cmidrule(r){1-1}
xgnn4mi      & 88.8[88.0,89.7] & 95.1[94.4,95.8] & 96.5[95.9,97.8] \\
ECG-IMN      & 89.4[88.6,90.2] & 94.2[93.2,95.2] & 98.5[98.3,98.8] \\
Transformer  & 90.0[89.2,90.8] & 95.4[94.5,96.2] & 94.4[93.6,95.1] \\
Inception1D  & 91.9[91.2,92.6] & \textbf{98.6}[98.0,99.1] & 99.1[98.9,99.2] \\
LSTM         & 92.1[91.3,92.8] & 98.1[97.5,98.7] & 95.7[95.3,96.1] \\
PRISM-ECG    & 92.5[91.8,93.1] & 95.0[93.7,96.2] & 98.9[98.7,99.1] \\
xresnet1d101 & \textbf{92.8}[92.2,93.5] & \textbf{98.6}[97.5,99.3] & \textbf{99.2}[99.0,99.3] \\
\midrule
\multicolumn{4}{l}{\textit{Fusion (two models)$^\dagger$}} \\
\cmidrule(r){1-1}
\makecell[l]{Inception1D +\\ \quad Inception1D} & 92.4 [91.7, 93.1] & 98.7 [98.1, 99.2] & 99.1 [99.0, 99.2] \\
\makecell[l]{PRISM-ECG +\\ \quad PRISM-ECG}     & 92.8 [92.2, 93.5] & 95.3 [94.0, 96.5] & 99.0 [98.8, 99.2] \\
\makecell[l]{Inception1D +\\ \quad PRISM-ECG}   & \textbf{93.2} [92.6, 93.9] & 98.5 [97.4, 99.2] & \textbf{99.2} [99.0, 99.3] \\
\makecell[l]{Inception1D + \\ \quad xresnet1d101}   & 93.1 [92.6, 93.9] & \textbf{98.9} [98.4, 99.4] & \textbf{99.2} [99.0, 99.3] \\

\bottomrule
\end{tabular}
}
\end{table}

\begin{table}[t]
\centering
\caption{ECG representations and summary features.
Counts are per transformation and per lead unless marked as total (*).
Sh.: Shapley player; --: excluded from Shapley analysis.
Grouped transformations share a player.}
\label{views}
\setlength{\tabcolsep}{3pt}
\renewcommand{\arraystretch}{0.85}
\footnotesize
\begin{tabular}{llrc}
\toprule
Transformation & Readout & Features & Sh. \\
\midrule
\multicolumn{4}{l}{\textbf{Series (native)}} \\
Raw signal & catch22 & 22 & 1 \\
Raw signal & amplitude statistics & 5 & 2 \\
Inter-lead & correlations and PCA & 39* & 3 \\
\midrule
\multicolumn{4}{l}{\textbf{Image}} \\
STFT / CWT (Morlet) & Haralick texture & 28 & 4 \\
GASF / GADF & Haralick texture & 28 & 5 \\
Markov transition field & Haralick texture & 28 & 6 \\
Recurrence plot & RQA statistics & 8 & 7 \\
\midrule
\multicolumn{4}{l}{\textbf{Graph}} \\
HVG / LPHVG ($\rho=1$) & network descriptors & 25 & 8 \\
Takens recurrence network & network descriptors & 25 & 9 \\
Quantile transition graph & network descriptors & 27 & 10 \\
Line graph $L(\mathrm{HVG})$ / $L(\mathrm{LPHVG})$
    & ordinal / mV statistics & 28 / 21 & -- / 11 \\
Multiplex HVG / LPHVG & inter-layer statistics & 98* & -- \\
Directed HVG / LPHVG & ordinal / mV statistics & 14 / 16 & -- / 12 \\
\bottomrule
\end{tabular}
\end{table}

Table~\ref{resultsdeep} evaluates GNNs on validation-selected graph views. PRISM-ECG significantly outperforms Inception1D on PTB-XL but underperforms it on CODE-15\%. Among all pairwise heterogeneous fusions, Inception1D + PRISM-ECG achieves AUROC close to Inception1D + xresnet1d101 on PTB-XL (difference +0.16 points, 95\% CI [−0.05, 0.40]) and CODE-15\% (−0.00, [−0.06, 0.04]), with 34$\times$ fewer parameters. On Chapman--Shaoxing, the GNN underperforms, likely because an architecture designed for line graphs is applied to a Takens recurrence network; a regularization change evaluated only on the validation set improved its AUROC by 2.4 points, supporting this explanation. Under the registered rule, the GNN uses the graph reading of the best view, and on Chapman--Shaoxing the best view, the recurrence plot, is read as a graph through the Takens network, since an image view would require a different deep architecture. A post-hoc analysis indicates that this choice was suboptimal: a CNN trained on the spectrogram, chosen on the validation set among the image views, reached a macro AUROC of 98.4\%, with no significant difference from the best deep model paired difference $-0.24$ [$-0.64$, $+0.18$]).es

\begin{figure}
    \centering
    \includegraphics[width=1.0\linewidth]{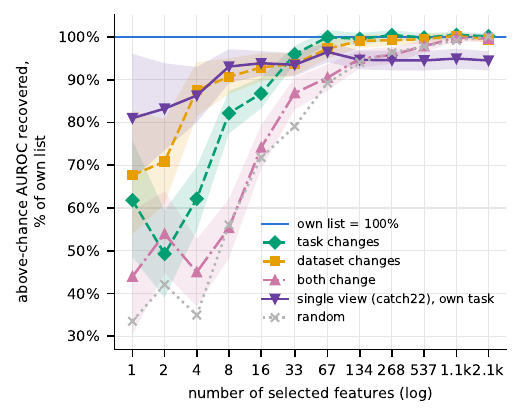}
    \caption{Transfer of feature selection to PTB-XL conduction disturbance (CD), boosting reader (exploratory test fold). For each budget $k$, the curve shows how much of the above-chance AUROC of the list pruned on PTB-XL CD is recovered by the $k$ features pruned on another source. PTB-XL superclasses (task changes, dataset fixed), CODE-15\% conduction labels (dataset changes, task fixed), Chapman rhythms (both change), or a random selection. Shaded bands: 95\% bootstrap CI. All lists are pruned from the same 15 feature families.}
    \label{recovery}
\end{figure}

\noindent\textbf{Dataset-Task control} To test whether the task-dependence of the Shapley ranks carries over to the selected features themselves, we transferred feature lists between tasks and datasets (Figure~\ref{recovery}). The target is PTB-XL conduction disturbance (CD); for each budget $k$, a boosting model is trained on the $k$ features pruned on a source task, and its above-chance AUROC is expressed as a share of that of the list pruned on PTB-XL CD itself. Four sources are compared: PTB-XL superclasses, which change the task but keep the dataset; CODE-15\% conduction labels, which change the dataset but keep the task; Chapman rhythms, which change both; and a random selection. With few features, keeping the task matters more than keeping the dataset: with four features, the list pruned on CODE-15\% conduction recovers 88\% [81, 94] of the own list, against 62\% [55, 70] for the PTB-XL superclass list. The few top-ranked features therefore follow the task and transfer across datasets, consistent with the Shapley ranks, whereas the middle of the list is partly dataset-specific, which is why we prune each dataset separately. Conversely, with small budgets, a single view pruned for the target task (catch22, about 81--86\% of the above-chance AUROC with one to four features) outperforms a multi-view list selected for a different task on the same dataset (about 49--62\%), whereas with larger budgets the multi-view lists reach a higher ceiling; multiple views thus help when they are selected for the task, and a poorly selected multi-view representation can be worse than a single well-selected view.

Together with the negative contributions of some views in the linear screening (Fig.~\ref{Shapley}), these results answer the question in the title: multiple views do not always improve ECG classification. With small feature budgets, which are the ones most amenable to inspection, a multi-view feature list selected for an unrelated task and dataset recovers about as much of the above-chance AUROC as a random selection of the same size, and a list selected for a related task on the same dataset recovers only part of it. The benefit of multiple views therefore depends on selecting them for the task at hand, rather than on the number of views available.

\section{Conclusions and limitations}
We proposed PRISM-ECG to systematically evaluate multi-view representations for ECG classification across three datasets. Rather than assuming that views are complementary, we measure their contributions and show that adding representations does not always improve performance and can, in some cases, be detrimental.

Gradient boosting on selected views achieved similar AUROC to MiniROCKET across all three datasets, with a statistically significant improvement on CODE-15\%. Its performance was close to MiniROCKET in point estimates, although equivalence was not established. The deep models showed more nuanced results. On PTB-XL, the graph neural network occupied the low-parameter, high-performance region of the Pareto frontier, and the equal-weight fusion outperformed xresnet1d101 with a fraction of its parameters. On Chapman--Shaoxing, it did not reach the best performance, for the reasons discussed.

Our work has five main limitations. First, the evaluated views are not exhaustive; symbolic, dictionary-based, random convolutional, and series-to-series representations were not considered as separete views. Second, view selection was performed within each dataset, leaving generalization under population or acquisition shifts untested. Third, the fusion analyses are post-hoc and require confirmation on independent datasets under a new registration. Fourth, although the handcrafted features have explicit mathematical meanings, this feature-level transparency does not imply interpretability of model predictions or clinical explanations. Finally, all views must be extracted before selection, and limited support for graph operations on mobile hardware constrains deployment efficiency.

\bibliographystyle{IEEEtran}
\bibliography{IEEE}
\vspace{12pt}

\end{document}